\documentclass[preprint]{cas-sc}

\usepackage[authoryear]{natbib}
\usepackage{multirow}%
\usepackage{adjustbox}%
\usepackage{tabularx}%
\usepackage{makecell}

\def\tsc#1{\csdef{#1}{\textsc{\lowercase{#1}}\xspace}}
\tsc{WGM}
\tsc{QE}

\AtBeginDocument{\renewcommand{\printorcid}{}}

\begin{document}
\let\WriteBookmarks\relax
\def\floatpagepagefraction{1}
\def\textpagefraction{.001}

\shorttitle{HyFi-Flow for Hybrid Financial Data Synthesis}    

\shortauthors{Yayun Xu et~al.}  

\title [mode = title]{HyFi-Flow: Dependency-Preserving Latent Generation for Hybrid Financial Data Synthesis}  



%

\author[1,2]{Yayun Xu}





\affiliation[1]{organization={School of Software, Shandong University},
                addressline={No. 1500 Shunhua Road},
                city={Jinan},
                postcode={250101},
                state={Shandong},
                country={China}}

\author[1,2]{Yongqing Zheng}
\cormark[1]
\author[3]{Chunyan Miao}
\author[1,2]{Yuliang Shi}

\affiliation[2]{organization={Dareway Intelligent Technology Co., Ltd.},
                addressline={No. 1579 Wenbo Road},
                city={Jinan},
                postcode={250200},
                state={Shandong},
                country={China}}

\affiliation[3]{organization={WeBank-NTU Joint Research Institute on Fintech},
                organization={Nanyang Technological University},
                addressline={50 Nanyang Avenue},
                city={Singapore},
                postcode={639798},
                country={Singapore}}

\author[1]{Yuehan Su}
\author[3]{Di Wang}

\begin{abstract}
Modeling personal financial risk often relies on both customer profile and temporal financial records, which together constitute hybrid financial data. Though highly valuable, access to such data is often restricted by privacy regulations and institutional data silos, creating a paramount need for high-fidelity synthetic financial data generation. A key challenge of such data generation lies in preserving the structural dependencies between customer profile attributes and temporal financial records, which most existing generative paradigms do not explicitly model. To address this challenge, we propose HyFi-Flow, an end-to-end model for dependency-preserving latent generation of hybrid financial data. HyFi-Flow leverages a gated dependency-aware attention mechanism and latent flow matching to learn dependency-aware latent representations and generate synthetic samples while preserving structural dependencies between customer profile attributes and temporal financial records. This work provides a new perspective on hybrid financial data synthesis by explicitly treating dependency preservation as a central objective rather than an implicit consequence of generation. Extensive experiments on two large-scale public datasets (Home Credit and Fannie Mae) and a real-world proprietary financial dataset show that HyFi-Flow delivers the strongest overall performance among competitive baselines, attaining the most top-two rankings across distributional fidelity, temporal consistency, structural dependency preservation, and downstream predictive utility. Ablation studies further demonstrate the effectiveness of the proposed design and the contribution of individual components.
\end{abstract}



\maketitle

\section{Introduction}\label{sec1}
Financial risk assessment is fundamental to a wide range of real-world decision-making scenarios \citep{creditscoring}. For example, mortgage lenders evaluate default risk leveraging both borrower profile and repayment history. The effectiveness of these applications usually depends on the availability of large-scale financial data for building reliable predictive models. Such data typically comprise both customer profile (e.g., age, occupation, income, etc.) and temporal financial records (e.g., repayment history, transaction records, account behaviors, etc.) \citep{DBLP:journals/misq/WangJZ23}, which together form \textit{hybrid financial data}. By jointly modeling these heterogeneous components, predictive models can capture both long-term customer characteristics and evolving financial patterns that are critical for risk-aware decision making \citep{DBLP:journals/nca/ValdrighiRPGHFGBVWR25}. Therefore, access to a large volume of high-quality financial data is essential for developing reliable risk assessment models across diverse application scenarios.

However, obtaining such data remains challenging due to privacy regulations, compliance requirements, and institutional data silos, which limit the availability and accessibility of large-scale financial data reservoirs \citep{DBLP:conf/icaif/SattarovSB23}. This limitation has motivated the development of synthetic financial data generation methods \citep{antimoney, DBLP:journals/patterns/AchterbergHDS25, DBLP:journals/corr/abs-2512-21791} as a promising approach for augmenting data availability and enabling data-driven modeling in scenarios with limited access to real-world data.

Recent advances in generative modeling have significantly improved the synthesis of homogeneous financial data, including tabular data \citep{DBLP:conf/icaif/MahrousP25, TabDiff} and time-series data \citep{CSDI, DBLP:journals/tomccap/DogariuSBLKI22}. However, realistic financial risk modeling rarely depends on tabular or time-series data alone. Instead, risk-related signals arise from the interaction between customer profiles and temporal financial records \citep{Lessmann2015, MunozCancino2023}. For example, borrowers with similar incomes may exhibit substantially different repayment trajectories, while long-term transaction patterns often reveal latent financial conditions that cannot be inferred from profile attributes alone. Therefore, synthetic financial data should preserve not only the marginal distributions of customer profile attributes and temporal financial records but also the intrinsic dependencies between them.

Generating such hybrid financial data remains challenging. Existing attempts can be broadly characterized by three modeling strategies. The first strategy, representation-level fusion (e.g., \citep{DBLP:journals/jbd/FonsecaB23}), transforms heterogeneous structures into a shared representation by flattening temporal sequences or replicating profile attributes. Though these approaches enable the application of conventional tabular generative models, it often distorts temporal dynamics and weakens semantic consistency. The second strategy, decoupled generation, models customer profile attributes and temporal financial records, separately and subsequently combines them. Such approaches effectively approximate the joint distribution as $P(S, X) \approx P(S)P(X)$, disregarding the dependencies between profile attributes and temporal records. The third strategy, joint modeling, generates both components within a shared architecture allowing them to be learned jointly during generation. However, existing approaches do not explicitly formulate the preservation of profile–temporal dependencies as a central objective of the generation process. This limitation is particularly problematic for financial risk modeling, where predictive signals often arise from integrating heterogeneous borrower information, including customer profile and evolving financial behaviors \citep{Lessmann2015, MunozCancino2023}.

We argue that hybrid financial data synthesis should be viewed as a dependency-preserving generation problem. The primary challenge lies not merely in generating realistic profiles and temporal sequences individually, but in preserving the structural dependencies that govern their relationship. These dependencies are critical for downstream risk assessment tasks because predictive signals frequently emerge from the relationship between customer characteristics and evolving financial records. Nevertheless, existing generative models have not yet explicitly addressed the preservation of such dependencies in hybrid financial data, resulting in synthetic datasets that may appear realistic at the marginal level while failing to preserve the joint characteristics required for reliable downstream analysis.

To address this challenge, we propose HyFi-Flow, a dependency-preserving latent generation model for hybrid financial data synthesis. HyFi-Flow learns dependency-aware latent representations for customer profile attributes and temporal financial records and explicitly preserves their structural dependencies through a gated attention mechanism. Furthermore, HyFi-Flow formulates hybrid data generation as a latent flow matching problem, enabling continuous generative dynamics while maintaining structural consistency across heterogeneous data components. By jointly modeling profile and records information in the latent space, HyFi-Flow preserves both component-level fidelity and dependency-level coherence during generation.

We evaluate HyFi-Flow on three financial datasets, including the public Home Credit consumer credit dataset, a large-scale public mortgage dataset derived from Fannie Mae, and a proprietary financial dataset. Experimental results demonstrate that HyFi-Flow consistently outperforms competitive baselines from representation-level fusion, decoupled generation, and joint modeling paradigms. Specifically, HyFi-Flow achieves superior performance in distributional fidelity, temporal consistency, structural dependency preservation, and downstream predictive utility. These results highlight the importance of dependency-preserving generation for realistic hybrid financial data synthesis. \textbf{This work provides a new perspective on hybrid financial data synthesis by explicitly treating dependency preservation as a central objective rather than an implicit consequence of generation.}

The key contributions of this work are as follows:

1) We formulate hybrid financial data synthesis as a dependency-preserving generation problem and identify structural dependency preservation as a key challenge for realistic financial data generation.

2) We propose HyFi-Flow, a dependency-preserving latent generation model that learns dependency-aware representations through bidirectional interaction learning and models continuous latent generative dynamics in the latent space via flow matching.

3) We conduct extensive experiments on both public and proprietary financial datasets, demonstrating significant improvements over existing approaches in data fidelity, dependency preservation, temporal consistency, and downstream predictive utility.

\section{Related Work}\label{sec2}

In this section, we review the relevant literature.
\subsection{Independent Component Generative Models}\label{subsec2}
Generative models have achieved remarkable success in synthesizing individual types of financial data. For tabular data, early approaches relied on VAEs and GANs (e.g., CTGAN~\citep{ctgan}, GTAB-GAN~\citep{ctabgan}), while recent advances have shifted towards diffusion models such as TabDDPM~\citep{tabddpm} and TabDiff~\citep{tabddpm} for modeling mixed-type attributes. For temporal financial records, models such as TimeGAN~\citep{timegan} and score-based models such as CSDI~\citep{CSDI} have demonstrated strong capability in capturing sequential dynamics. Despite their effectiveness in modeling individual data types, directly applying these approaches to synthesize hybrid financial data remains challenging due to their structural assumptions. Extending tabular generation models to incorporate temporal records usually requires transforming sequential information into a tabular representation or a fixed-length feature space. Such transformations may weaken temporal ordering and long-range dependencies \citep{DBLP:journals/jbi/XieYNOFHCL22, DBLP:conf/icml/CaiY25}. Conversely, adapting sequence generation models to incorporate customer profiles often treats profile attributes as additional contextual inputs, which may provide limited capability for explicitly modeling the dependencies between customer profile and temporal financial records.

\subsection{Dependency Preservation in Data Generation}
Preserving dependencies among data attributes and entities has become an important objective in synthetic data generation, because downstream analytical tasks often rely on relationships beyond marginal distributions. Existing studies have explored dependency-aware generation through modeling feature correlations, conditional dependencies, and inter-table relationships. In particular, relational and multi-table synthesis methods aim to preserve structural relationships across linked entities and tables~\citep{DBLP:conf/codaspy/EllikerTS24,DBLP:journals/tomccap/DogariuSBLKI22}. These methods have demonstrated the importance of maintaining dependency structures for realistic data synthesis. However, they primarily focus on homogeneous tabular or relational data and are not designed to preserve dependencies between heterogeneous components. Consequently, preserving structural dependencies between profile attributes and temporal records remains largely unexplored in hybrid financial data synthesis.
\subsection{Latent-Space Generative Modeling}
Latent-space generative models have demonstrated strong capabilities in modeling complex heterogeneous data distributions. Representative examples include Latent Diffusion models ~\citep{DBLP:conf/cvpr/RombachBLEO22} and TabSyn ~\citep{mixedtype}, which first learn compact latent representations and then perform generation in a continuous latent space. By decoupling representation learning from generation, latent-space-based approaches alleviate the challenges posed by high-dimensional and heterogeneous data structures. Recent advances in Continuous Normalizing Flows and Flow Matching provide an efficient mechanism for modeling continuous latent generative dynamics through deterministic trajectory learning~\citep{chen2018neuralode, grathwohl2018ffjord, lipman2023flowmatching, DBLP:conf/icml/Guzman-CorderoE25}. While these methods provide a promising foundation for modeling complex data distributions, they are not specifically designed to preserve structural dependencies between customer profile and temporal financial records in hybrid financial data.

Taken together, existing studies have advanced data generation and representation learning, but preserving structural dependencies between customer profile and temporal financial records remains challenging in hybrid financial data synthesis. These limitations motivate HyFi-Flow to learn dependency-aware latent representations and perform continuous generation in a shared latent space, where heterogeneous information and cross-component dependencies can be jointly preserved.

\section{Preliminaries}\label{sec3}

Let $\mathcal{D} = \{ (S_i, X_i) \}_{i=1}^{N}$ denote a hybrid financial dataset sampled from an unknown joint distribution $P_{\mathrm{data}}(S,X)$, where $i$ indexes individual financial samples and $N$ denotes the number of samples. Here, $S_i \in \mathcal{X}_s$ represents customer profile (e.g., age, occupation, income, etc.), while $X_i \in \mathbb{R}^{L\times F}$ denotes temporal financial records, where $L$ is the number of time steps and $F$ is the feature dimension. In real-world financial datasets, customer profile is typically represented as time-invariant attributes within an observation window, whereas temporal financial records capture evolving financial behaviors over time. The objective of hybrid financial data synthesis is to learn a generative model $P_{\theta}(S,X)$ that approximates the underlying data distribution and generates realistic synthetic samples.

Unlike conventional tabular or time-series generation, hybrid financial data contain heterogeneous customer profile and temporal financial records with non-trivial dependencies. Specifically, the joint distribution of customer profiles and temporal financial records cannot be reduced to independent marginal distributions \citep{Lessmann2015, MunozCancino2023}, i.e.,

\begin{equation}
    P_{\mathrm{data}}(S,X)\neq P_{\mathrm{data}}(S) P_{\mathrm{data}}(X).
    \label{eq:dependency}
\end{equation}

These dependencies encode the relationship between customer profiles and temporal financial records and constitute an important source of predictive information for downstream risk assessment tasks. Consequently, realistic hybrid data synthesis requires preserving not only the marginal distributions of individual components but also the dependency structures encoded in the joint distribution.

Based on this observation, we formulate hybrid financial data synthesis as a dependency-preserving generation problem. Given samples drawn from $P_{\mathrm{data}}(S,X)$, the objective is to learn a generative model $P_{\theta}(S,X)$ that preserves the joint distribution of hybrid financial data by simultaneously maintaining (i) component-level fidelity and (ii) structural dependencies between customer profile and temporal financial records.

\section{HyFi-Flow: Dependency-Preserving Latent Generation of Hybrid Financial Data}\label{sec4}

\begin{figure*}
    \centering
    \includegraphics[width=\textwidth]{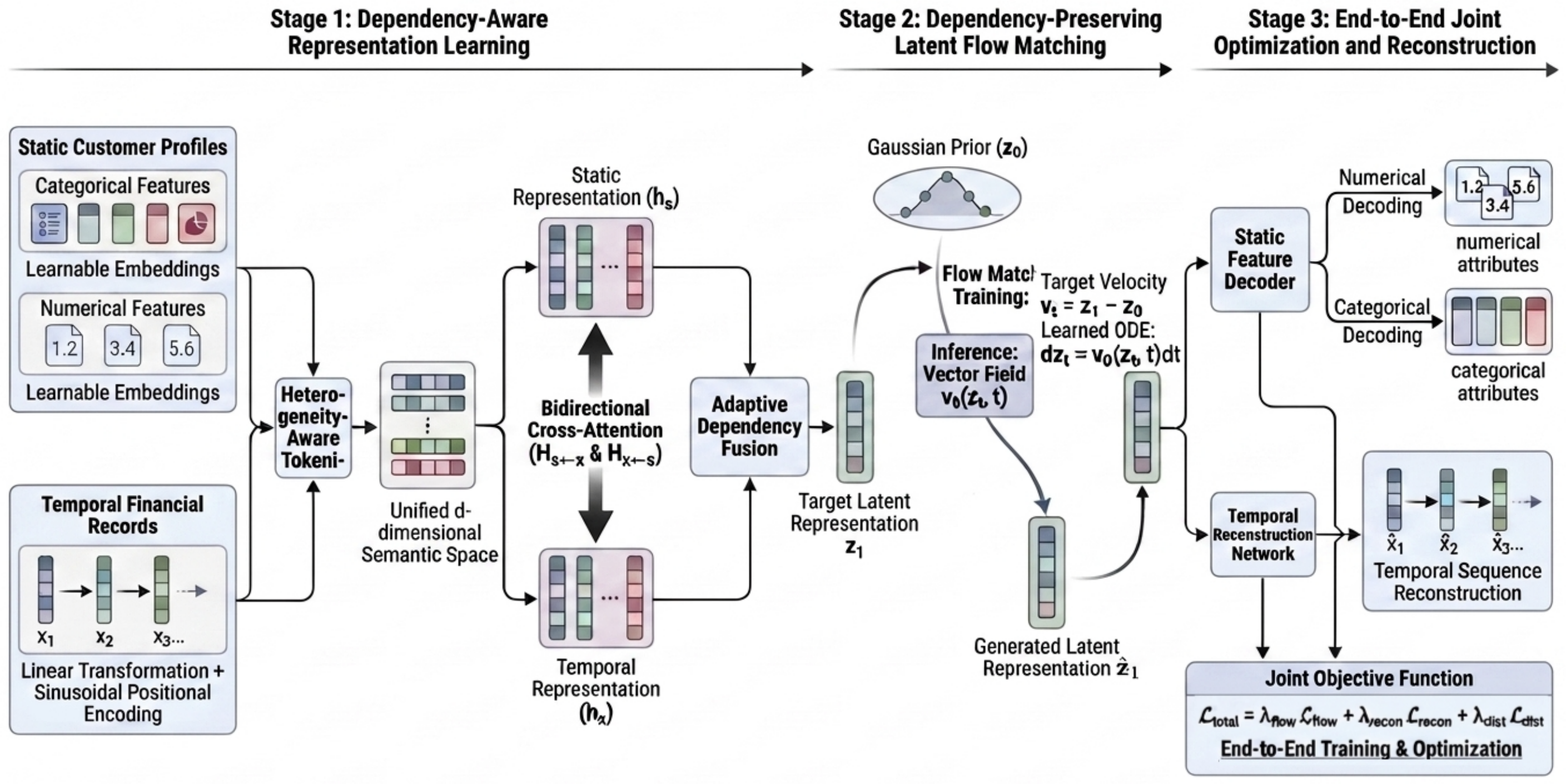}
    \caption{
        Overall architecture of HyFi-Flow.
        }
    \label{fig: architecture}
\end{figure*}

HyFi-Flow consists of three stages: dependency-aware representation learning, dependency-preserving latent generation, and end-to-end joint optimization. Figure \ref{fig: architecture} illustrates the overall architecture of HyFi-Flow.

\subsection{Dependency-Aware Representation Learning}\label{subsec4.1}
Effective representation learning should simultaneously address two challenges in hybrid financial data synthesis: aligning heterogeneous data structures within a shared latent space and explicitly capturing the dependencies between customer profile attributes and temporal financial records. To this end, HyFi-Flow adopts a dependency-aware representation learning module composed of three procedures: heterogeneity-aware tokenization, dependency interaction learning, and adaptive dependency fusion. The resulting latent representation serves as a foundation for subsequent generative modeling.

\subsubsection{Heterogeneity-Aware Tokenization}\label{subsubsec4.1}
Hybrid financial data comprise heterogeneous feature types, including categorical attributes, numerical variables, and temporal sequences. To align these components, HyFi-Flow transforms profile attributes and temporal observations into a shared latent space while preserving their respective structural characteristics.

\noindent\textbf{Customer Profile Tokenization.}
For the customer profile
$S=\{x_{\mathrm{cat}}^{j}\}_{j=1}^{M_c}
\cup
\{x_{\mathrm{num}}^{k}\}_{k=1}^{M_n}$, where $M_c$ and $M_n$ denote the numbers of categorical and numerical features, respectively.
We tokenize each feature independently to preserve feature-specific semantics and statistical characteristics. Categorical features are independently embedded into the latent space. Specifically, for each categorical feature $j$, the category value $x_{\mathrm{cat}}^{j}$ is first converted into an integer index. We then employ a learnable embedding table $\mathbf{E}_{\mathrm{cat}}^{j}\in\mathbb{R}^{C_j\times d}$ to obtain the corresponding feature token, where $C_j$ denotes the number of categories of the $j$th categorical feature.
\begin{equation}
\mathbf{h}_{\mathrm{cat}}^{j}
=
\mathbf{E}_{\mathrm{cat}}^{j}[x_{\mathrm{cat}}^{j}]
\in
\mathbb{R}^{d}.
\end{equation}
For each numerical feature $k$, we employ a feature-specific linear projection to map the scalar input into the latent space. The projected representation is passed through a GELU activation for nonlinear transformation and subsequently normalized by LayerNorm (LN) to obtain a numerical feature token:

\begin{equation}
\mathbf{h}_{\mathrm{num}}^{k}
=
\mathrm{LN}
\left(
\mathrm{GELU}
\left(
\mathbf{W}_{\mathrm{num}}^{k}x_{\mathrm{num}}^{k}
+
\mathbf{b}_{\mathrm{num}}^{k}
\right)
\right)
\in
\mathbb{R}^{d},
\end{equation}
where $\mathbf{W}_{\mathrm{num}}^{k}\in\mathbb{R}^{d\times1}$ and $\mathbf{b}_{\mathrm{num}}^{k}\in\mathbb{R}^{d}$ are learnable parameters. This feature-specific projection enables the model to capture heterogeneous statistical characteristics of financial variables. The resulting profile representation is obtained by stacking all tokenized categorical and numerical features:
\begin{equation}
\mathbf{H}_{s}
=
\left[
\{
\mathbf{h}_{\mathrm{num}}^{k}
\}_{k=1}^{M_n},
\{
\mathbf{h}_{\mathrm{cat}}^{j}
\}_{j=1}^{M_c}
\right]
\in
\mathbb{R}^{M\times d},
\end{equation}
where $[\cdot,\cdot]$ denotes the concatenation operation and $M=M_n+M_c$ denotes the total number of profile feature tokens.

\noindent\textbf{Temporal Financial Record Tokenization.}
For temporal financial records
$X$,
each time step is projected into the same latent space and augmented with sinusoidal positional encoding:

\begin{equation}
\label{temporal_token}
\mathbf{H}_{x}
=
X\mathbf{W}_{x}
+
\mathbf{P},
\end{equation}
where
$\mathbf{H}_{x}\in\mathbb{R}^{L\times d}$ denotes the temporal token representation, $\mathbf{W}_{x}\in\mathbb{R}^{F\times d}$
is a learnable projection matrix, and
$\mathbf{P}\in\mathbb{R}^{L\times d}$
denotes the positional encoding.

\bigskip
This heterogeneity-aware tokenization projects customer profiles and temporal financial records into a shared latent space while preserving their respective structural characteristics.

\subsubsection{Dependency Interaction Learning}

While tokenization projects heterogeneous components into a shared representation space, it does not explicitly capture the dependencies between customer profile attributes and temporal financial records. Simple fusion strategies, such as concatenation followed by multilayer perceptrons (MLPs), may combine heterogeneous information but provide limited capability to model the structured dependencies encoded in the joint distribution. Therefore, HyFi-Flow adopts a bidirectional interaction mechanism that enables information exchange between customer profile attributes and temporal financial records while preserving their intrinsic structures.

\noindent\textbf{Bidirectional Dependency Interaction.}
To explicitly capture the dependencies between customer profile attributes and temporal financial records, HyFi-Flow performs bidirectional cross-attention over their tokenized representations. With $\mathbf{H}_{s}$ and $\mathbf{H}_{x}$ denoting the tokenized representations of customer profile and temporal financial records, respectively, the bidirectional interactions are formulated as 
\begin{equation}
\begin{aligned}
\mathbf{H}_{s \leftarrow x}
=
\mathrm{MHA}
(
&\mathbf{Q}=\mathbf{H}_{s},
\mathbf{K}=\mathbf{H}_{x}, 
&\mathbf{V}=\mathbf{H}_{x}, 
\mathrm{mask}=\mathbf{M}_{\mathrm{pad}}
),
\end{aligned}
\end{equation}
\begin{equation}
\mathbf{H}_{x\leftarrow s}
=
\mathrm{MHA}
(
\mathbf{Q}=\mathbf{H}_{x}, 
\mathbf{K}=\mathbf{H}_{s},
\mathbf{V}=\mathbf{H}_{s}
),
\end{equation}
where $\mathrm{MHA}(\cdot)$ denotes the multi-head attention mechanism~\citep{DBLP:conf/nips/VaswaniSPUJGKP17} and $\mathbf{M}_{\mathrm{pad}}\in\{0,1\}^{L}$ denotes the temporal padding mask. The temporal-to-profile attention operation enriches profile representations with temporal contextual information, while the profile-to-temporal attention injects profile information into temporal representations. These bidirectional attention operations enable dependency-aware information exchange between customer profile attributes and temporal financial records.

\noindent\textbf{Masked Aggregation.}
Because temporal sequences may contain padded positions, we perform masked aggregation to obtain a fixed-dimensional sequential representation while excluding invalid time steps. Specifically, the aggregated temporal representation is computed as
\begin{equation}
\mathbf{h}_{x}
=
\frac{
\sum_{l=1}^{L}
\mathbf{M}_{\mathrm{pad}}^{l}
\mathbf{H}_{x\leftarrow s}^{l}
}
{
\sum_{l=1}^{L}
\mathbf{M}_{\mathrm{pad}}^{l}
},
\end{equation}
where $\mathbf{M}_{\mathrm{pad}}^{l}=1$ indicates a valid time step and $0$ represents padding.
The profile representation is then obtained by average pooling:
\begin{equation}
\mathbf{h}_{s}
=
\frac{1}{M}
\sum_{j=1}^{M}
\mathbf{H}_{s\leftarrow x}^{j}.
\end{equation}
The resulting representations $\mathbf{h}_s$ and $\mathbf{h}_x$ provide compact dependency-aware summaries of profile and records information, respectively, for subsequent adaptive fusion.

\subsubsection{Adaptive Dependency Fusion}
Although bidirectional interaction enables information exchange between profile and temporal records, the relative importance of the two components may vary across samples. A fixed fusion strategy assigns identical contributions to profile and temporal representations for all samples, limiting its ability to capture diverse dependency patterns. To address this limitation, HyFi-Flow adopts a learnable gating mechanism that dynamically balances customer profile and temporal financial records representations:
\begin{equation}
\mathbf{g}
=
\sigma
\Big(
\mathbf{W}_{g}
[
\mathbf{h}_{s}
,
\mathbf{h}_{x}
,
(\mathbf{h}_{s}\odot\mathbf{h}_{x})
]
+
\mathbf{b}_{g}
\Big)
\in(0,1)^d,
\end{equation}
where $\sigma(\cdot)$ denotes the sigmoid activation function, $\odot$ denotes element-wise multiplication, $\mathbf{W}_{g}\in\mathbb{R}^{d\times3d}$ and 
$\mathbf{b}_{g}\in\mathbb{R}^{d}$ are learnable parameters. The interaction term enables the gate to capture dependency patterns arising from the joint representation of customer profile attributes and temporal financial records information.

The final latent representation is computed as:
\begin{equation}
\mathbf{z}_{1}
=
\mathbf{W}_{out}
(
\mathbf{g}\odot\mathbf{h}_{s}
+
(\mathbf{1}-\mathbf{g})\odot\mathbf{h}_{x}
),
\end{equation}
where $\mathbf{W}_{out}\in\mathbb{R}^{d\times d}$ is a learnable projection matrix. By dynamically balancing information from both components, the fusion process preserves dependency signals while reducing the influence of component-specific noise. The resulting latent representation jointly encodes component-level characteristics and profile-temporal dependency information.

\subsection{Dependency-Preserving Latent Generation}\label{subsec4.2}
The learned latent representation provides a structured generation space that abstracts heterogeneous observations while retaining profile-temporal dependency information. Directly modeling hybrid financial data in the original observation space is challenging due to mixed feature types and complex dependency structures. Therefore, HyFi-Flow performs generative modeling in the latent space, where dependency-aware latent states serve as the target of generation:
\begin{equation}
\mathbf{z}_1 \sim P_{\mathcal Z},
\end{equation}
where $P_{\mathcal Z}$ denotes the dependency-aware latent distribution.

\noindent\textbf{Latent Flow Matching.}
To model the latent distribution $P_{\mathcal{Z}}$, HyFi-Flow learns a continuous transformation from a simple prior distribution to the dependency-aware latent distribution. Specifically, we construct a continuous probability path between a standard Gaussian prior $\mathbf{z}_0 \sim \mathcal{N}(\mathbf{0}, \mathbf{I})$ and the dependency-aware latent states $\mathbf{z}_1$ obtained from the representation learning module by linearly interpolating between them. This choice provides a simple closed-form trajectory with a constant velocity target, facilitating efficient and stable optimization:

\begin{equation}
\mathbf{z}_t = (1 - t)\mathbf{z}_0 + t\mathbf{z}_1, \quad t \in [0,1].
\end{equation}
The corresponding target vector field is given by:
\begin{equation}
\mathbf{v}_t(\mathbf{z}_t)
=
\frac{d}{dt}\mathbf{z}_t
=
\mathbf{z}_1-\mathbf{z}_0,
\end{equation}
We parameterize the vector field $\mathbf{v}_{\theta}(\mathbf{z}_t,t):\mathbb{R}^{d}\times[0,1]\rightarrow\mathbb{R}^{d}$ using a multilayer perceptron with Adaptive Layer Normalization (AdaLN)-based conditioning~\citep{peebles2023scalable}. Specifically, the time variable $t$ is embedded and used to generate adaptive scale and shift parameters, which modulate intermediate latent features through AdaLN layers. The resulting network predicts the velocity field $\mathbf{v}_{\theta}(\mathbf{z}_t,t)$, which is trained to approximate the target vector field through the following flow matching objective~\citep{lipman2023flowmatching}:

\begin{equation}
\mathcal{L}_{\text{flow}} = \mathbb{E}_{t, \mathbf{z}_0, \mathbf{z}_1} \left[ \big\| \mathbf{v}_\theta(\mathbf{z}_t, t) - (\mathbf{z}_1 - \mathbf{z}_0) \big\|_2^2 \right],
\end{equation}
where $t\sim U(0, 1)$ is uniformly sampled from the interpolation interval, $\mathbb{E}[\cdot]$ denotes expectation over $t$, $\mathbf{z}_0$, and $\mathbf{z}_1$, while $\|\cdot\|_2^2$ denotes the squared $\ell_2$ norm.

\noindent\textbf{Latent Sampling and Generation.}
At inference time, we sample $\mathbf{z}_0 \sim \mathcal{N}(\mathbf{0}, \mathbf{I})$ and numerically solve the ordinary differential equation (ODE) defined by the learned velocity field from $t=0$ to $t=1$ using a 50-step Euler scheme. Specifically, with a step size $\Delta t=1/50$, the latent state is iteratively updated as:

\begin{equation}
\mathbf{z}_{t+\Delta t}
=
\mathbf{z}_{t}
+
\mathbf{v}_{\theta}(\mathbf{z}_{t},t)\Delta t.
\end{equation}
After 50 integration steps, the resulting latent representation $\hat{\mathbf{z}}_1$ serves as the generated latent state for subsequent decoding.

\subsection{End-to-End Joint Optimization}\label{subsec4.3}

The dependency-aware latent representation learned through representation learning and latent generation needs to be mapped back to the original hybrid financial data space for synthetic data generation. Therefore, HyFi-Flow jointly optimizes the encoder, latent flow generator, and decoder under a unified objective, promoting consistency between latent generation and data reconstruction.

\noindent\textbf{Hybrid Decoding.}
The generated latent representation $\hat{\mathbf{z}}_1$ is mapped back to the original hybrid financial data space through a heterogeneous decoder. Specifically, a projection module first expands $\hat{\mathbf{z}}_1$ and separates it into two reconstruction-oriented components:
\begin{equation}
[\mathbf{z}_{s};\mathbf{z}_{x}]
=
f_{\mathrm{proj}}(\hat{\mathbf{z}_1}),
\end{equation}
where $f_{\mathrm{proj}}(\cdot)$ consists of two linear layers with a GELU activation and transforms the latent representation into two latent codes corresponding to customer profile attributes and temporal financial records, respectively.

For customer profile attributes, heterogeneous attributes are reconstructed through feature-specific decoding heads:
\begin{equation}
\hat{\mathbf{x}}_{\mathrm{s}}
=
f_{\mathrm{s}}(\mathbf{z}_{s}),
\end{equation}
where $f_{\mathrm{s}}(\cdot)$ comprises a multi-layer regression head for numerical variables and individual linear classification heads for categorical variables. Accordingly, the profile reconstruction outputs consist of numerical predictions $\hat{\mathbf{x}}_{\mathrm{num}}$ and categorical probability vectors $\{\hat{\mathbf{p}}_{\mathrm{cat}}^j\}_{j=1}^{M_c}$, corresponding to the numerical and categorical profile features, respectively.

For temporal records, we adopt a context-aware decoder with sample-specific temporal modulation. Specifically, $\mathbf{z}_{x}$ is broadcasted along the temporal dimension and combined with the positional encoding $\mathbf{P}$ defined in Eq.~\ref{temporal_token}. A Transformer encoder extracts contextualized temporal representations $\mathbf{U}_{x}$, which are mapped back to the original feature space to obtain the base reconstruction $\hat{\mathbf{X}}_{\mathrm{base}}$:
\begin{equation}
\mathbf{U}_{x}
=
\mathrm{Transformer}
\left(
\mathbf{1}_{L}\mathbf{z}_{x}^{\top}
+
\mathbf{P}
\right),
\end{equation}
\begin{equation}
\hat{\mathbf{X}}_{\mathrm{base}}
=
f_{\mathrm{x}}(\mathbf{U}_{x}),
\end{equation}
where $f_{\mathrm{x}}(\cdot)$ is a feed-forward reconstruction network and $\mathbf{1}_{L} \in \mathbb{R}^{L \times 1}$ is an all-ones vector. To adapt the base reconstruction to sample-specific temporal patterns, a lightweight MLP predicts bounded scaling and additive shift parameters from $\mathbf{U}_{x}$ and $\mathbf{1}_{L}\mathbf{z}_{x}^{\top}$:
\begin{equation}
\begin{aligned}
\relax [\mathbf{A},\mathbf{B}]
&= f_{\mathrm{mod}}\left(
[\mathbf{U}_{x};\mathbf{1}_{L}\mathbf{z}_{x}^{\top}]
\right),\\
\hat{\mathbf{X}}
&= \hat{\mathbf{X}}_{\mathrm{base}}
\odot \left(\mathbf{1}_{L\times F}+\alpha\tanh(\mathbf{A})\right)
+\mathbf{B},
\end{aligned}
\end{equation}
where $[\cdot;\cdot]$ denotes concatenation along the feature dimension and $\mathbf{A},\mathbf{B}\in\mathbb{R}^{L\times F}$ denote the scaling and additive shift parameters, respectively. The scaling factor $\alpha\in(0,1)$ bounds the multiplicative adjustment to $(1-\alpha,1+\alpha)$ and is set to $0.3$ in our implementation.

The decoder reconstructs hybrid financial data from the latent representation, enabling reconstruction-based supervision during training. At inference time, the generated latent state $\hat{\mathbf{z}}_1$ is passed through the same decoder to produce synthetic hybrid financial data.

\noindent\textbf{Joint Objective.}
HyFi-Flow is trained with a unified objective that jointly optimizes latent generation, hybrid data reconstruction, and latent distribution regularization:
\begin{equation}
\mathcal{L}_{\text{total}} = \lambda_{\text{flow}} \mathcal{L}_{\text{flow}} + \lambda_{\text{recon}} \mathcal{L}_{\text{recon}}+ \lambda_{\text{dist}} \mathcal{L}_{\text{dist}},
\end{equation}
where $\lambda_{\text{flow}}$, $\lambda_{\text{recon}}$, and $\lambda_{\text{dist}}$ are coefficients balancing different optimization objectives. The reconstruction loss $\mathcal{L}_{\text{recon}}$ is defined as:
\begin{equation}
\begin{aligned}
\mathcal{L}_{\text{recon}} 
={} \lambda_{\text{num}} \frac{1}{M_{\text{n}}} \| \hat{\mathbf{x}}_{\text{num}} - \mathbf{x}_{\text{num}} \|_2^2
+{} \lambda_{\text{cat}} \frac{1}{M_{\text{c}}} \sum_{j=1}^{M_{\text{c}}} \text{CE}\big(\hat{\mathbf{p}}_{\text{cat}}^{(j)}, x_{\text{cat}}^{(j)}\big) \\
+{} \lambda_{\text{x}} \frac{1}{\|\mathbf{M}_{\text{pad}}\|_1 \cdot F} \big\| (\hat{\mathbf{X}} - \mathbf{X}) \odot (\mathbf{M}_{\text{pad}} \mathbf{1}_F^\top) \big\|_2^2,
\end{aligned} \label{eq:recon_loss}
\end{equation}
where $\lambda_{\mathrm{num}}$, $\lambda_{\mathrm{cat}}$, and $\lambda_{\mathrm{x}}$ balance numerical, categorical, and temporal reconstruction objectives, respectively, and $\mathbf{M}_{\text{pad}}$ masks invalid time steps and is broadcast across the feature dimension via $\mathbf{1}_F^\top$. The normalization denominator $\|\mathbf{M}_{\text{pad}}\|_1 \cdot F$ ensures that the loss is averaged over valid time steps only. 

To regularize the latent distribution and prevent representation collapse, we further introduce:
\begin{equation}
\mathcal{L}_{\mathrm{dist}}
=
\beta_{\mu}
\|\boldsymbol{\mu}_{z}\|_2^2
+
\beta_{\sigma}
\|
\boldsymbol{\sigma}_{z}-\mathbf{1}
\|_2^2
+
\beta_{c}
\|
\mathrm{Corr}(\mathbf{z})-\mathbf{I}
\|_{2, \text{off}}^2,
\end{equation}
where $\boldsymbol{\mu}_{z}$ and $\boldsymbol{\sigma}_{z}$ denote the batch-wise mean and standard deviation of latent representations, respectively. $\operatorname{Corr}(\mathbf{z})$ denotes the latent correlation matrix, and $\beta_{\mu}$, $\beta_{\sigma}$, and $\beta_c$ are coefficients that control the contributions of the mean, variance, and correlation regularization terms, respectively. The operator $\|\cdot\|_{2,\text{off}}$ denotes the $\ell_2$ norm computed over the off-diagonal elements of a matrix, encouraging decorrelation among latent dimensions.

In our implementation, the reconstruction objective is assigned a larger weight than the flow objective (i.e., $\lambda_{\text{recon}}>\lambda_{\text{flow}}$) to encourage the latent representation to preserve component-level information while learning smooth generative dynamics.

\section{Experimental Results}\label{sec5}

In this section, we evaluate HyFi-Flow in terms of data fidelity, dependency preservation, and downstream predictive utility, comparing it against a diverse set of competitive baselines. To assess the generalization capability across different financial scenerios, we conduct experiments on three hybrid financial datasets, including a public consumer credit dataset, a large-scale public mortgage dataset, and a low-resource proprietary dataset. Each dataset contains customer profiles and temporal financial records. We further perform ablation studies to analyze the contributions of all key components in HyFi-Flow.

\subsection{Experimental Setup}\label{subsec5.1}

\noindent\textbf{Datasets and Evaluation Regimes.}
We evaluate HyFi-Flow across three financial scenarios to assess its effectiveness under different data regimes, including public consumer credit data, large-scale mortgage data, and a low-resource proprietary financial dataset. For all datasets, following common preprocessing practices in financial data modeling, samples with naturally occurring missing values in either customer profile or temporal financial records are removed during preprocessing to construct complete hybrid financial datasets. The resulting datasets are used for all subsequent experiments. Datailed preprocessing procedures are provided in Appendix~\ref{secA1}.
\begin{itemize}
    \item \textbf{Dataset A: Public Consumer Credit Data (Home Credit).}
    This dataset is derived from the publicly available Home Credit Default Risk dataset released by Home Credit Group \citep{homecredit}, which focuses on predicting loan repayment difficulties from heterogeneous customer information. We construct hybrid financial samples by merging customer profiles with corresponding monthly credit behavior records. After preprocessing, we obtain $17,551$ valid samples, where each sample contains $15$ profile attributes ($9$ numerical and $6$ categorical) together with temporal credit records of length $L \in [1,24]$ containing $7$ temporal variables. The dataset exhibits a moderate class imbalance, with a default-to-non-default ratio of approximately 1:11. The combination of customer-level attributes and evolving credit histories provides a representative benchmark for evaluating hybrid financial data generation in consumer credit scenarios.
    
    \item \textbf{Dataset B: Public Mortgage Data (Fannie Mae).} This dataset is derived from the publicly available Single-Family Loan Performance Data released by Fannie Mae \citep{fanniemae}, one of the largest mortgage financing institutions in the United States. We randomly sampled $50,000$ hybrid financial samples and obtained $43,968$ valid samples after preprocessing. Each sample consists of 15 profile attributes (7 numerical and 8 categorical) together with mortgage repayment records of length $L \in [1,8]$ containing 1 temporal variable. The dataset exhibits severe class imbalance, with a default-no-non-default ratio of approximately 1:399. Compared with consumer credit data, this dataset represents a large-scale mortgage repayment scenario with relatively structured temporal payment histories, providing an additional evaluation setting for assessing the generalization capability of hybrid financial data synthetic models.
    
    \item \textbf{Dataset C: Private Housing Provident Fund Data (Proprietary).} This proprietary dataset was obtained through a research collaboration with a housing provident fund management center and covers account records collected from 2017 to 2025. Specifically, the dataset contains anonymized housing provident fund account records, including 19 profile attributes (12 numerical and 7 categorical) together with variable-length account activity histories of up to $L=116$ time steps containing 2 temporal variables. The original dataset contains $1,000$ samples, from which 714 valid samples remain after preprocessing. Unlike public benchmark datasets with larger sample sizes, this dataset contains relatively limited observations but substantially longer account activity histories, providing an additional evaluation setting for examining the robustness of hybrid financial data generation under data-scarce conditions. Due to data privacy and governance requirements, the dataset is not publicly available and can only be accessed through the corresponding research collaboration with the data-owning institution.
\end{itemize}

Together, these three datasets cover diverse financial environments with different scales, temporal characteristics, and risk distributions. They enable a comprehensive evaluation of HyFi-Flow in terms of high-fidelity hybrid financial data generation, profile-temporal dependency preservation, and downstream predictive utility across different financial regimes. Detailed attribute descriptions are provided in Appendix~\ref{secA2}.

\bigskip
\noindent\textbf{Baselines.}
We compare HyFi-Flow against competitive models from the three paradigms discussed in Section \ref{sec1}. 

\begin{enumerate}
    \item \textbf{Flatten-and-Generate baselines:} CTGAN~\citep{ctgan}, TVAE~\citep{tvae}, and TabDDPM~\citep{tabddpm}.
    
    \item \textbf{Decoupled Generation baseline:} FourierFlows~\citep{DBLP:conf/iclr/AlaaCS21}.
    
    \item \textbf{Joint Generation baselines:} TimeGAN~\citep{timegan} and TimeVAE~\citep{timevae}.
\end{enumerate}
CTGAN and TVAE are implemented using the SDV library~\citep{sdv}, while TimeGAN, TimeVAE, FourierFlows, and TabDDPM are implemented using the corresponding implementations available in the synthcity framework~\citep{synthcity} with recommended default settings. All baseline models are executed using CPU-only computation on the same machine equipped with an Apple M2 chip and 8 GB of unified memory.

\bigskip
\noindent\textbf{Evaluation Protocol.}
All experiments are conducted under the same computational environment,  preprocessing protocol and evaluation protocol to ensure fair comparisons among HyFi-Flow and baseline models. Detailed implementation configurations and hyperparameter settings are provided in Appendix~\ref{secA3}. Training dynamics and latent
regularization behavior are further examined in Appendix~\ref{secA4}. We evaluate HyFi-Flow from three perspectives that directly correspond to its primary design objectives: (i) data fidelity, (ii) dependency preservation, and (iii) downstream utility~\citep{DBLP:conf/icaif/MahrousP25,DBLP:journals/corr/EstebanHR17}.

\begin{itemize}
    \item \textbf{Data Fidelity.} 
    We assess whether the generated customer profile attributes and temporal financial records faithfully preserve the statistical characteristics of real data, including both local distributional accuracy and global diversity. 
    For the tabular component, we evaluate marginal distributions and pairwise relationships among profile variables using SDMetrics (Column Shapes and Column Pair Trends), together with the Total Variation Distance (TVD) for categorical variables. 
    For temporal records, we evaluate temporal autocorrelation structures using ACF-MAE. 
    Additionally, we compute the Joint Distribution Diversity Ratio (JDDR) to evaluate global sample dispersion in the hybrid feature space, where values closer to 1 indicate better diversity preservation. The detailed formulation of JDDR is provided in Appendix~\ref{secB1}.

    \item \textbf{Dependency Preservation.}
    We evaluate whether profile-temporal dependencies are preserved. Instead of relying on correlation-based measures, which are limited to linear relationships, we adopt a nonlinear dependency measure based on the Hilbert--Schmidt Independence Criterion (HSIC)~\citep{gretton2005hsic}. Specifically, we compute the Bounded Dependency HSIC Discrepancy (BDHD), defined as a normalized and symmetric difference between the HSIC-based dependency strengths measured on real and synthetic data. This formulation produces a normalized discrepancy score, where lower values indicate better preservation of profile-temporal dependencies. The detailed formulation of BDHD is provided in Appendix~\ref{secB2}. 

    \item \textbf{Downstream Utility.} 
    We assess the practical usability of synthetic data in predictive tasks. 
    This is evaluated using the Train-on-Synthetic, Test-on-Real (TSTR) protocol with an XGBoost~\citep{chen2016xgboost} model, comparing performance against a Train-Real, Test-Real (TRTR) reference. The detailed TSTR evaluation protocol is provided in Appendix~\ref{secB3}. Beyond utility evaluation, we additionally analyze the privacy characteristics of generated samples using nearest-neighbor based metrics, including Distance to Closest Record (DCR) and Nearest Neighbor Distance Ratio (NNDR). Detailed definitions and results are provided in Appendix~\ref{SecC1}.
\end{itemize}

\subsection{Key Results with Discussions}\label{subsec5.2}

In this subsection, we first evaluate the overall quality of the generated hybrid financial data and compare HyFi-Flow with competitive baselines. We then analyze the extent to which different approaches preserve profile-temporal dependency structures during generation and finally assess their robustness across diverse financial data regimes. The results on the three datasets are reported in Tables~\ref{tab:homecredit_results}, ~\ref{tab:fannie_mae} and~\ref{tab:private_results}, respectively.

\begin{table}[t]
\centering
\caption{
Overall performance on hybrid data synthesis (Home Credit dataset)}
\label{tab:homecredit_results}
\begin{tabular}{lccccccc}
\toprule
Model
&TVD $\downarrow$
&Shape $\uparrow$
&Trend $\uparrow$ 
&ACF $\downarrow$ 
&JDDR ($\rightarrow$1) 
&BDHD $\downarrow$ 
&TSTR $\uparrow$ \\
\midrule

CTGAN                    &0.1130  &0.8559  &0.7240  &0.1922  &\textbf{1.0107}  &0.3324  &81.31\%  \\
TVAE                     &0.3357  &0.6681  &0.8185  &\textbf{0.1357}  &0.8457  &0.6051  &74.93\%  \\
TabDDPM                  &\textbf{0.0201}  &0.6873  &0.4585  &0.2334  &5.3478  &0.3590  &61.63\%  \\
FourierFlow (dec.)       &\underline{0.0464}  &\underline{0.9291}  &\underline{0.8880}  &0.2049  &\underline{1.0511}  &\underline{0.0641}  &\underline{85.26\%}  \\
TimeGAN (joint)          &0.1487  &0.7282  &0.7072  &0.2904  &0.6528  &0.4811  &76.15\%  \\
TimeVAE (joint)          &0.2996  &0.7639  &0.6921  &0.3072  &0.7289  &0.2816  &80.67\%  \\

\midrule
\textbf{HyFi-Flow (ours)}  &0.0602  &\textbf{0.9348}   &\textbf{0.9166}  &\underline{0.1740}  &0.9220  &\textbf{0.0033}  &\textbf{96.67\%}  \\
\bottomrule
\multicolumn{8}{l}{\footnotesize{
\textbf{Notes.} 
The best results are shown in \textbf{bold}, while the second-best results are \underline{underlined}.
}}
\end{tabular}
\vspace{0.5em}
\end{table}

\begin{table}[t]
\centering
\caption{Overall performance on hybrid data synthesis (Fannie Mae dataset)}
\label{tab:fannie_mae}

\begin{tabular}{lccccccc}
\toprule
Model & TVD $\downarrow$ & Shape $\uparrow$ & Trend $\uparrow$ & ACF $\downarrow$ & JDDR ($\rightarrow$1) & BDHD $\downarrow$ & TSTR $\uparrow$\\
\midrule
CTGAN              & \underline{0.0953}    & \underline{0.8337}   & \underline{0.7795}   & \underline{0.3942}  & 0.7533  & 0.8639 & 17.36\% \\
TVAE               & 0.1750    & 0.8036   & 0.7398   & \textbf{0.3754}  & \underline{0.8281}  & 0.9361 & \textbf{30.40\%} \\
TabDDPM            & 0.3201    & 0.5490   & 0.2601   & 0.6512  & 7.1542  & 0.9426 & 0.00\% \\
FourierFlow (dec.)        & \textbf{0.0613}    & 0.8284   & \textbf{0.8736}   & 0.5147  & 1.2116  & \underline{0.5707} & 0.00\% \\
TimeGAN (joint)      & 0.1969    & 0.7106   & 0.5979   & 0.4774  & 0.8229  & 0.6045 & 0.00\% \\
TimeVAE (joint)      & 0.3356    & 0.6541   & 0.5035   & 0.4386  & 2.2027  & 0.7473 & 0.00\%\\
\midrule
\textbf{HyFi-Flow (ours)}   & \underline{0.0613}    & \textbf{0.8776}   & 0.7634   & 0.5835  & \textbf{1.0028}  & \textbf{0.3423}  & \underline{23.20\%} \\
\bottomrule
\end{tabular}
\vspace{0.5em}
\end{table}

\begin{table}[t]
\centering
\caption{
Overall performance on hybrid data synthesis (Proprietary dataset)}
\label{tab:private_results}
\begin{tabular}{lccccccc}
\toprule
Model 
& TVD $\downarrow$ 
& Shape $\uparrow$ 
& Trend $\uparrow$ 
& ACF $\downarrow$ 
& JDDR ($\rightarrow$1) 
& BDHD $\downarrow$ 
& TSTR $\uparrow$ \\
\midrule

CTGAN                    &\textbf{0.0758}  &\underline{0.8106}  &\textbf{0.6808}  &0.2654  &\underline{1.0712}  & 0.4058  &42.28\%  \\
TVAE                     &0.4848  &0.6234  &0.3720  &\textbf{0.1182}  &0.4793  &0.4495  &\underline{53.26\%}  \\
TabDDPM                  &0.5124  &0.4769  &0.2569  &0.2559  &4.9975  &0.8251  &25.08\%  \\
FourierFlow (dec.)        &0.3684  &0.4970  &0.4254  &0.2269  &1.0745  &\textbf{0.0024}  &49.02\%  \\
TimeGAN (joint)           &0.7427  &0.1622  &0.1736  &0.3323  &0.4361  &0.9555  &28.26\%  \\
TimeVAE (joint)           &0.4846  &0.4692  &0.3028  &\underline{0.1365}  &0.8327  &0.6415  &51.52\%  \\

\midrule
\textbf{HyFi-Flow (ours)}  &\underline{0.0932}  &\textbf{0.8285}  &\underline{0.6568}  & 0.6268  &\textbf{0.9910}  &\underline{0.1876}  &\textbf{79.99\%}  \\
\bottomrule
\end{tabular}

\vspace{0.5em}
\end{table}

\noindent\textbf{Overall Performance.}
Across the three financial datasets, HyFi-Flow demonstrates competitive performance in data fidelity, profile-temporal
dependency preservation, and downstream utility, although its performance varies across evaluation metrics and datasets. These results demonstrate the effectiveness of HyFi-Flow in generating hybrid financial data with preserved profile-temporal dependencies, competitive data fidelity, and strong task-relevant predictive utility across diverse financial scenarios.

Specifically, on the Home Credit dataset, HyFi-Flow achieves the highest Shape (0.9348), Trend (0.9166), and TSTR (96.67\%) scores, together with the lowest BDHD (0.0033). These results demonstrate strong profile-temporal dependency preservation and downstream predictive utility, while also indicating favorable performance in temporal pattern reproduction. Although TabDDPM achieves the lowest TVD (0.0201), its Trend score (0.4585) and TSTR utility (61.63\%) are substantially lower than those of HyFi-Flow. FourierFlow also achieves competitive results, including a Shape score of 0.9291 and a Trend score of 0.888, but its TSTR utility (85.26\%) is inferior to that of HyFi-Flow. 

On the Fannie Mae dataset, HyFi-Flow achieves the highest Shape score (0.8776), the JDDR score closest to 1 (1.0028), and the lowest BDHD (0.3423). Its TVD (0.061314) is also close to that of FourierFlow (0.061289). HyFi-Flow achieves a TSTR utility of 23.2\%, ranking second among the evaluated methods, follow behind TVAE (30.4\%). Several baselines yield zero TSTR utility on this dataset. Because the downstream task involves regression on the unpaid principal balance (UPB) field in the Fannie Mae loan performance data, the raw prediction scores reported in Appendix~\ref{secC2} indicate that these models fail to generalize effectively to the real test distribution, resulting in negative $R^2$ values and zero utility after normalization. Overall, HyFi-Flow exhibits strong performance in structural fidelity and dependency preservation, although TVAE achieves higher downstream utility in this setting.

On the proprietary dataset, HyFi-Flow achieves the highest Shape score (0.8285), the JDDR score closest to 1 (0.991), and the highest TSTR utility (79.99\%). It also obtains the second-lowest TVD (0.0932) and the second-lowest BDHD (0.1876), indicating competitive distributional fidelity and profile-temporal dependency preservation. However, its ACF error (0.6268) is higher than those of all evaluated baselines, revealing a limitation in reproducing the temporal records. One possible explanation is that the generated FSE records do not fully reproduce the piecewise-stable patterns observed in the real data, which include gradual increases followed by extended periods of unchanged values. Such differences in temporal evolution may contribute to the observed ACF discrepancy. 

In general, HyFi-Flow performs particularly well in preserving profile-temporal dependencies, distributional fidelity, and downstream predictive information. However, its temporal consistency varies across datasets, highlighting the importance of evaluating synthetic hybrid
financial data using complementary metrics rather than relying
on a single measure of generation quality.

\noindent\textbf{Dependency Preservation Analysis.}
Preserving profile-temporal dependency structures is a central objective of HyFi-Flow. As reported in Tables~\ref{tab:homecredit_results}, \ref{tab:fannie_mae}, and \ref{tab:private_results}, HyFi-Flow achieves the lowest BDHD on the Home Credit and Fannie Mae datasets, and the second-lowest BDHD on the proprietary dataset. Specifically, its BDHD scores are 0.0033, 0.3423, and 0.1876, respectively. These results indicate that HyFi-Flow effectively preserves profile-temporal dependencies across different financial data regimes.

These results suggest that minimizing dependency discrepancy alone is
insufficient for hybrid financial data generation. Instead, effective
generation requires jointly preserving static-temporal dependency structures, data fidelity, and task-relevant predictive information. HyFi-Flow achieves this balance through shared latent representation learning, resulting in high-quality synthetic hybrid financial data across diverse financial scenarios.

\subsection{Computational Cost Analysis}\label{subsec5.3}

\begin{table}[t]
\centering
\caption{Computational cost comparison on the Home Credit dataset. Training time is measured as the wall-clock time required for optimization, excluding preprocessing. Generation time is measured for synthesizing 17,551 hybrid financial samples.}
\label{tab:runtime}
\begin{tabular}{lccc}
\toprule
Model 
& Optimization Schedule  
& Training Time (min)  
& Generation Time (s)  \\
\midrule
CTGAN                    &60 epochs  &121.64  &33.37  \\
TVAE                     &60 epochs  &57.94  &4.14  \\
TabDDPM                  &3000 iterations  &43.75  &142.03  \\
FourierFlow (dec.)       &50 iterations  &50.81  &402.05  \\
TimeGAN (joint)          &50 iterations  &162.94  &438.56  \\
TimeVAE (joint)          &50 iterations  &52.17  &27013.79  \\

\midrule
\textbf{HyFi-Flow (ours)}  &60 epochs  &43.87  &62.40  \\
\bottomrule
\end{tabular}
\vspace{0.5em}
\end{table}

Because different generative models adopt different optimization procedures and training schedules, we report wall-clock runtime to characterize their practical computational requirements. As shown in Table~\ref{tab:runtime}, HyFi-Flow achieves a favorable balance between computational cost and generation efficiency on the Home Credit dataset. It requires 43.87 minutes for training and 62.4 seconds for synthesizing 17,551 hybrid financial samples, following a reasonable favorable range compared with existing hybrid data generation approaches. Although several lightweight baselines such as TVAE and CTGAN achieve a shorter generation time, they do not provide comparable performance in preserving profile-temporal dependencies and downstream utility.

The additional computational overhead of HyFi-Flow mainly arises from the shared latent representation learning and latent flow transport process, which are introduced to preserve profile-temporal dependency structures during generation. Nevertheless, the generation cost remains practical compared with more computationally intensive sequential generation approaches, such as TimeGAN and TimeVAE. These results demonstrate that HyFi-Flow improves the
quality of hybrid financial data generation with reasonable computational requirements.

\subsection{Business Utility Analysis}\label{subsec5.4}
The practical value of synthetic financial data largely depends on whether it can retain the predictive information required for downstream financial modeling.
As shown in Tables~\ref{tab:homecredit_results}, \ref{tab:fannie_mae}, and
\ref{tab:private_results}, HyFi-Flow achieves the strongest overall utility retention on Home Credit and private dataset, while on Fannie Mae it ranks second only to TVAE, indicating that its generated hybrid financial data preserve predictive information required for downstream tasks. This strong utility performance is closely associated with its ability to maintain profile-temporal dependency structures in the shared latent space.
Interestingly, baseline models that achieve relatively stronger dependency preservation as measured by BDHD also tend to obtain better downstream utility than the rest. For example, FourierFlow achieves competitive BDHD scores on the Fannie Mae and Home Credit datasets and correspondingly obtains higher TSTR performance than several other baselines. However, its downstream utility remains lower than HyFi-Flow, suggesting that dependency preservation
alone is insufficient without jointly maintaining data fidelity and predictive structures. These results highlight the importance of preserving profile-temporal dependencies while simultaneously retaining task-relevant information during hybrid financial data generation. We further evaluate sample-level privacy characteristics using nearest-neighbor based metrics. Detailed privacy evaluation results are reported in Appendix~\ref{SecC1}.

\subsection{Ablation Studies}\label{subsec5.5}
We conduct ablation studies to examine the contribution of individual components to the quality of generated hybrid financial data. Because synthetic data generation involves multiple objectives, we evaluate each component in terms of its effects on distributional fidelity, temporal consistency, and downstream utility.

Table~\ref{tab:ablation_results} reports the ablation results on the Home Credit dataset. Overall, the intact HyFi-Flow model achieves the best performance in distributional fidelity, profile-temporal dependency preservation, and downstream predictive utility, while remaining competitive in temporal consistency. Removing individual components leads to lower TSTR and substantially higher BDHD, although few ablated variants achieve better results on specific metrics. These findings suggest that the proposed components contribute differently to the overall quality of synthetic hybrid financial data.

\begin{table}[t]
\centering
\setlength{\tabcolsep}{3.0pt}
\caption{
Ablation study of key architectural components in HyFi-Flow on the Home Credit dataset}
\label{tab:ablation_results}

\begin{tabular}{lccccccc}
\toprule
Model & TVD $\downarrow$ & Shape $\uparrow$ & Trend $\uparrow$ & ACF $\downarrow$ & JDDR ($\rightarrow$1) & BDHD $\downarrow$ & TSTR $\uparrow$\\
\midrule
  \textbf{HyFi-Flow}  &\textbf{0.0602}  &\textbf{0.9348}   &\underline{0.9166}  &0.1740  &\underline{0.9220}  &\textbf{0.0033}  &\textbf{96.67\%} \\
w/o Bi-Dep. &0.0931    &\underline{0.9296}    &0.9007    &0.2379    &0.9145    &0.0306    &\underline{92.01\%}   \\
w/o Feature Tok.   &0.1140    &0.9117    &0.8691    &\textbf{0.1615}    &0.8830    &\underline{0.0176}    &91.42\%   \\
w/o Loss Balancing     &\underline{0.0882}    &0.9108    &\textbf{0.9202}    &\underline{0.1667}    &\textbf{0.9396}    &0.1024    &91.06\%    \\
\bottomrule
\end{tabular}
\vspace{0.5em}
\begin{minipage}{\linewidth}
\footnotesize
\textbf{Notes.} 
w/o Bi-Dep.\ disables bidirectional dependency interaction learning; 
w/o Feature Tok.\ removes feature-wise tokenization for tabular attributes;
w/o Loss Balancing\ sets equal weights for the reconstruction and flow objectives.
\end{minipage}
\vspace{0.5em}
\end{table}

\noindent\textbf{Effect of Bidirectional Dependency Modeling.}
Removing bidirectional dependency modeling increases BDHD from
0.0033 to 0.0306 and TVD from 0.0602 to 0.0931, while Trend
decreases from 0.9166 to 0.9007 and TSTR drops from 96.67\%
to 92.01\%. Although the ablated model retains relatively close Shape and JDDR scores, its substantially higher BDHD indicates that unidirectional dependency modeling is less effective in preserving the dependency structure between customer profile attributes and temporal financial records. These results highlight the importance of bidirectional dependency interaction learning for capturing cross-component dependencies and maintaining the overall quality of generated hybrid financial data.

\noindent\textbf{Effect of Feature-wise Tokenization.}
Removing feature-wise tokenization leads to a notable increase in TVD (from 0.0602 to 0.114) and in BDHD (from 0.0033 to 0.0176). Shape and Trend also decrease, from 0.9348 to 0.9117 and from 0.9166 to 0.8691, respectively. Although ACF improves from 0.174 to 0.1615, this gain is accompanied by weaker distributional fidelity, dependency preservation, and downstream utility, with TSTR decreasing to 91.42\%. These results demonstrate the importance of feature-wise tokenization for maintaining distributional fidelity and profile-temporal dependency preservation in generated hybrid financial data.

\noindent\textbf{Effect of Loss Balancing.}
Replacing the proposed loss balancing strategy with equal weights for the reconstruction and flow objectives increases BDHD from 0.0033 to 0.1024 and TVD from 0.0602 to 0.0882. Shape decreases from 0.9348 to 0.9108, and TSTR drops from 96.67\% to 91.06\%. Although Trend and JDDR improve to 0.9202 and 0.9396, respectively, these gains do not offset the substantial degradation in dependency preservation and the decline in downstream utility. This result highlights the importance of loss balancing in coordinating the learning objectives and avoiding an unfavorable trade-off among the quality dimensions of generated hybrid financial data.

\section{Conclusion}\label{sec6}
In this work, we propose HyFi-Flow, a unified model for hybrid financial data synthesis. By formulating hybrid synthesis as a dependency-preserving generation problem, HyFi-Flow learns coherent profile-temporal representations within a shared latent space and generates realistic hybrid financial samples while maintaining their underlying dependency structures. Extensive experiments on both public and proprietary financial datasets demonstrate that HyFi-Flow achieves strong performance in data fidelity, profile-temporal dependency preservation, diversity retention, and downstream predictive utility. The results further suggest that realistic hybrid financial data generation requires preserving profile-temporal dependencies throughout the generative process rather than only matching marginal distributions or temporal patterns. Going forward, we plan to extend HyFi-Flow toward incomplete hybrid financial data scenarios by developing generative models that can infer latent financial states from partially observed data while preserving cross-component dependencies.

\bibliographystyle{cas-model2-names}

\bibliography{hyfi-flow_ref}

\newpage
\appendix
\section{Experimental Details}\label{secA}
To ensure complete transparency and reproducibility of our experimental results, we provide comprehensive details regarding the data processing pipeline, network configurations, and optimization strategies utilized in evaluating HyFi-Flow.

\subsection{Data Preprocessing}\label{secA1}
We apply a unified preprocessing pipeline to both public and private datasets prior to model training. Customer profiles and temporal financial records are first aligned using shared customer identifiers, and temporal sequences are sorted chronologically according to their timestamps. Continuous numerical attributes are standardized using feature-wise zero-mean normalization. Samples containing missing values were removed during preprocessing. Categorical variables are transformed into integer indices for embedding-based representation learning. Temporal sequences are represented as fixed-length tensors, where the maximum sequence length is determined according to the characteristics of each dataset. Sequences shorter than $L$ are post-padded with zeros, and a binary padding mask $\mathbf{M}_{\mathrm{pad}} \in \{0,1\}^L$ is generated to distinguish valid observations from padded regions. Continuous temporal features are standardized feature-wise using statistics computed only from valid (unmasked) time steps in order to avoid padding-induced bias.

\subsection{Dataset Description}\label{secA2}
The detailed attributes used in each dataset are summarized in Tables~\ref{tab:attribute_configurations}. 
For each dataset, we categorize variables into customer profile and temporal financial records according to their roles in hybrid financial modeling.
\begin{table}[t]
\centering
\caption{Attribute configurations of evaluated datasets.}
\label{tab:attribute_configurations}
\begin{tabularx}{\textwidth}{l l X}
\toprule
Dataset & Variable Type & Attributes \\
\midrule

\multirow{3}{*}{Fannie Mae}
& Numerical&
Orig\_Interest\_Rate, Orig\_UPB, Orig\_Loan\_Term, Orig\_LTV, 
Num\_Borrowers, DTI, Borrower\_Credit\_Score\_Orig
\\

& Categorical &
Channel, Servicer\_Name, First\_Time\_Home\_Buyer\_Ind, 
Loan\_Purpose, Property\_Type, Property\_State, 
Amortization\_Type, Curr\_Loan\_Delinq\_Status
\\

& Temporal &
Total\_Principal\_Curr
\\
\midrule

\multirow{3}{*}{Home Credit}
& Numerical &
EXT\_SOURCE\_1, EXT\_SOURCE\_2, EXT\_SOURCE\_3, 
AMT\_INCOME\_TOTAL, AMT\_CREDIT, AMT\_ANNUITY, 
DAYS\_BIRTH, DAYS\_EMPLOYED, DAYS\_ID\_PUBLISH
\\

& Categorical &
CODE\_GENDER, FLAG\_OWN\_CAR, FLAG\_OWN\_REALTY, 
NAME\_INCOME\_TYPE, NAME\_EDUCATION\_TYPE, 
NAME\_FAMILY\_STATUS
\\

& Temporal &
AMT\_BALANCE, AMT\_CREDIT\_LIMIT\_ACTUAL, 
AMT\_DRAWINGS\_ATM\_CURRENT, AMT\_DRAWINGS\_CURRENT, 
AMT\_PAYMENT\_TOTAL\_CURRENT, CNT\_DRAWINGS\_CURRENT, 
SK\_DPD
\\
\midrule

\multirow{3}{*}{Private H.P.F.}
& Numerical &
AGE, JTYSR, DKYE, DKQS, FWJZMJ, FWZJ, GFSFK, 
GRJCBL, GRJCJS, GRZHYE, DWJCRS, DWFCRS
\\

& Categorical &
XINGBIE, FWZL, FWXZ, DWLSGX, DWJJLX, DWSSHY, DKZT
\\

& Temporal &
FSE, GRZHYE
\\

\bottomrule
\end{tabularx}
\end{table}

\subsection{Implementation Details}\label{secA3}
HyFi-Flow was implemented in PyTorch and executed on a local machine using CPU-based computation. The latent dimension was set to $d=256$. Categorical variables were represented using learnable embeddings, while numerical features were projected through single-layer MLPs with GELU activations and Layer Normalization. Temporal sequences were linearly projected to the same latent space and combined with sinusoidal positional encodings.

Profile-temporal dependency interactions were modeled using single-layer Multi-Head Attention with $8$ heads and dropout rate $0.1$. The latent flow matching module was parameterized using a $6$-block residual MLP with hidden dimension $512$ and AdaLN conditioning. ODE trajectories were solved using Euler integration with $50$ steps during inference.

The model was trained end-to-end using AdamW~\citep{loshchilov2017adamw} with learning rate $10^{-3}$, weight decay $10^{-5}$, batch size $64$, and $60$ training epochs. Loss weights were set to $\lambda_{\mathrm{flow}}=1.0$, $\lambda_{\mathrm{recon}}=10.0$, and $\lambda_{\mathrm{dist}}=0.5$. The larger reconstruction weight encourages the latent space to remain informative, while the flow objective learns smooth generative dynamics within the learned latent manifold.

By default, the reconstruction loss weights are set to unity
($\lambda_{\mathrm{num}}=\lambda_{\mathrm{cat}}=\lambda_{\mathrm{x}}=1.0$)
for both public benchmark datasets (Home Credit and Fannie Mae), without
dataset-specific tuning of these weights. For the proprietary dataset,
which has a longer temporal horizon ($L=116$) but a relatively limited
sample size ($N=714$), we adjust the weights to
$\lambda_{\mathrm{num}}=1.6$,
$\lambda_{\mathrm{cat}}=2.0$, and
$\lambda_{\mathrm{x}}=0.8$.
This adjustment is intended to balance the numerical, categorical, and
temporal reconstruction objectives, reducing the relative contribution
of the temporal reconstruction loss while placing greater emphasis on
the 19 customer profile attributes relevant to downstream risk modeling.

For baseline comparisons, CTGAN and TVAE were implemented using the official \texttt{SDV} library, while TimeGAN, TimeVAE, FourierFlows, and TabDDPM were implemented using the \texttt{synthcity} framework with recommended default settings.

\subsection{Training Stability and Latent Regularization}\label{secA4}
\begin{figure}
    \centering
    \includegraphics[width=\textwidth]{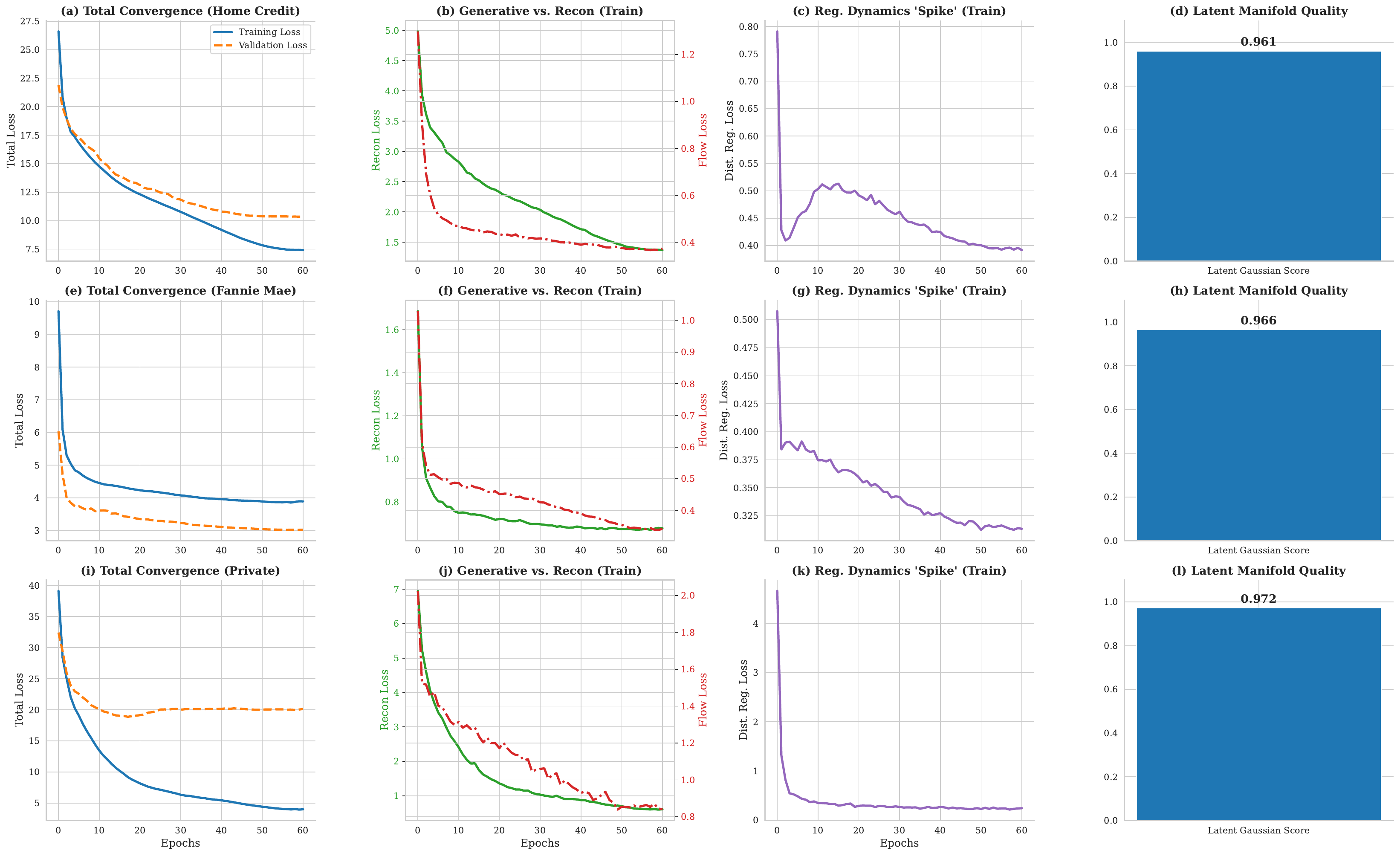}
    \caption{Training stability and latent regularization dynamics of HyFi-Flow on the three datasets. Panels (a,e) show total training and validation losses, panels (b,f) illustrate reconstruction and flow matching objectives, panels (c,g) present latent distribution regularization dynamics, and panels (d,h) report the final latent Gaussian alignment scores. The observed multi-objective optimization dynamics remain stable throughout training and are consistent with the representation-generation trade-off discussed in Section 4.4.}
    \label{fig:training_curves}
\end{figure}

Figure~\ref{fig:training_curves} presents the training dynamics of HyFi-Flow on both datasets. Training and validation losses converge stably without optimization divergence. While mild overfitting can be observed on the proprietary dataset due to the limited sample size, the overall optimization process remains stable throughout training.

The reconstruction, flow matching, and latent regularization objectives all exhibit smooth convergence behavior. In addition, the latent Gaussian alignment scores remain consistently high across both datasets, indicating that the learned latent representations stay well aligned with the Gaussian prior and support stable latent flow matching during generation.

\section{Evaluation Protocol and Metrics}\label{secB}
To ensure rigorous evaluation across heterogeneous modalities, we provide the detailed formulations of the primary evaluation metrics used in Section 5.

\subsection{Joint Distribution Diversity Ratio (JDDR)}\label{secB1}
To evaluate diversity preservation in the hybrid feature space, we compute the Joint Distribution Diversity Ratio (JDDR), which measures the relative global dispersion between real and synthetic data distributions.

Directly computing pairwise distances across large hybrid datasets requires $\mathcal{O}(N^2)$ complexity and becomes computationally expensive for large-scale evaluation. Therefore, we perform random subset sampling and extract a representative subset of size $N_s = \min(5000, N)$ from both the real and synthetic datasets.

For each subset, we construct a shared hybrid representation by combining profile attributes with padding-aware temporal summary representations. Pairwise Euclidean distance matrices are then computed for both the real distribution ($\mathbf{D}_{\mathrm{real}}$) and the synthetic distribution ($\mathbf{D}_{\mathrm{fake}}$). The mean pairwise dispersion is estimated using the upper-triangular non-diagonal entries:

\begin{equation}
\bar{d}=\mathrm{mean}\left(\mathrm{upper\_tri}(\mathbf{D})\right).
\end{equation}
The JDDR metric is defined as:
\begin{equation}
\mathrm{JDDR}
=
\begin{cases}
\dfrac{\bar{d}_{\mathrm{fake}}}{\bar{d}_{\mathrm{real}}},
& \bar{d}_{\mathrm{real}}>0,\\[6pt]
0,
& \bar{d}_{\mathrm{real}}=0.
\end{cases}
\end{equation}

A JDDR value below $1$ indicates reduced diversity and potential mode concentration, whereas values substantially above $1$ suggest variance inflation or out-of-distribution dispersion. Values close to $1$ indicate similar global diversity between real and synthetic distributions.

\subsection{Bounded Dependency HSIC Discrepancy (BDHD)}
\label{secB2}
Traditional linear correlation measures (e.g., Pearson correlation) are often insufficient for capturing complex nonlinear dependencies between profile and temporal components. To quantify profile-temporal dependency preservation, we adopt the Hilbert--Schmidt Independence Criterion (HSIC), a kernel-based dependence measure capable of detecting general nonlinear relationships. Let $\mathbf{S} \in \mathbb{R}^{n \times d_s}$ denote the profile features and $\tilde{\mathbf{X}} \in \mathbb{R}^{n \times d_{\tilde{x}}}$ denote the extracted temporal statistics for $n$ sampled instances. Categorical variables in $\mathbf{S}$ are transformed using one-hot encoding, and all features are standardized prior to evaluation. Using Radial Basis Function (RBF) kernels, the empirical HSIC estimator is defined as
\begin{equation}
\operatorname{HSIC}(\mathbf{S},\tilde{\mathbf{X}})
=
\frac{1}{(n-1)^2}
\operatorname{Tr}(\mathbf{K}_c \mathbf{L}_c),
\end{equation}
where $\mathbf{K}_c$ and $\mathbf{L}_c$ denote the centered kernel matrices for $\mathbf{S}$ and $\tilde{\mathbf{X}}$, respectively.

Directly comparing HSIC values may underestimate dependency degradation when both real and synthetic dependencies are weak. To improve robustness, we introduce an auxiliary penalty term that explicitly penalizes severe reductions in synthetic dependency strength. The final BDHD metric is defined as
\begin{align}
\delta_{\mathrm{diff}}
&=
\frac{\lvert \mathrm{HSIC}_{\mathrm{real}}-\mathrm{HSIC}_{\mathrm{fake}}\rvert}{\mathrm{HSIC}_{\mathrm{real}}+\mathrm{HSIC}_{\mathrm{fake}}+\epsilon}, \\
\gamma_{\mathrm{penalty}}
&=
\max\Bigl(0,\, \tau - \frac{\mathrm{HSIC}_{\mathrm{fake}}}{\mathrm{HSIC}_{\mathrm{real}}+\epsilon}\Bigr), \\
\mathrm{BDHD}
&=
\delta_{\mathrm{diff}} + \lambda_{\mathrm{penalty}}\,\gamma_{\mathrm{penalty}},
\end{align}
where $\epsilon=10^{-8}$ ensures numerical stability, $\tau=0.5$ denotes an empirical dependency-strength threshold, and $\lambda_{\mathrm{penalty}}=0.5$ controls the penalty contribution.
The discrepancy term $\delta_{\mathrm{diff}}$ measures the normalized structural deviation between real and synthetic profile-temporal dependencies, while the auxiliary penalty explicitly penalizes severe reductions in dependency strength. Lower BDHD values indicate better preservation of nonlinear profile-temporal relationships.

\subsection{Downstream Predictive Utility (TSTR) Protocol}\label{secB3}

To evaluate whether the synthesized hybrid financial data preserve meaningful predictive structures, we adopt the standard Train-on-Synthetic, Test-on-Real (TSTR) protocol. The objective is to assess whether downstream models trained exclusively on synthetic data can generalize to real financial distributions.

Since tree-based predictors require fixed-dimensional inputs, each hybrid sample is transformed into a shared feature representation by concatenating profile attributes with summary statistics extracted from temporal sequences. For each temporal variable, the sequence mean and standard deviation are computed using only valid (unmasked) observations to avoid padding-induced bias.

As the downstream predictive model, we employ XGBoost~\citep{chen2016xgboost} due to its strong performance on structured financial data. Identical hyperparameters are used across all experiments (\texttt{max\_depth}=6, \texttt{tree\_method=hist}) to ensure fair comparison among generative methods.

For each dataset, the real samples are split into $80\%$ training data and $20\%$ hold-out testing data. The Oracle Train-Real-Test-Real (TRTR) model is trained using the real training split, while TSTR models are trained exclusively on synthetic data generated by each method. All models are evaluated on the same real testing set.

The downstream tasks are defined according to the charateristics of each dataset. For the public Fannie Mae dataset, the severe imbalance in delinquency labels leads to unstable downstream classification performance under the TSTR setting. Therefore, we formulate the downstream task as regression on Original Unpaid Principal Balance (Original UPB), which provides a continuous target for evaluating whether synthetic data preserve financial predictive structures using the coefficient of determination ($R^2$). For the Home Credit and proprietary housing provident fund datasets, sufficient binary risk labels are available; therefore, the downstream tasks are formulated as binary overdue prediction and evaluated using the Macro F1-score.

Finally, the Utility Retention Rate is computed as

\begin{equation}
\text{Retention}
=
\frac{
\max(\text{Score}_{\text{TSTR}},0)
}{
\max(\text{Score}_{\text{TRTR}}, \epsilon)
}
\times 100\%,
\end{equation}
where $\epsilon = 10^{-4}$ ensures numerical stability.

The Utility Retention Rate provides a normalized comparison between synthetic-data-trained models and the oracle model, allowing downstream utility to be compared across datasets with different task formulations and evaluation metrics. 
A low or near-zero retention rate indicates that the corresponding synthetic data fail to preserve sufficient predictive relationships required for downstream tasks, causing models trained on synthetic samples to generalize poorly to real-world test distributions.
This protocol provides a practical assessment of whether synthetic hybrid financial data preserve the predictive structures and profile-temporal dependencies required for downstream financial risk modeling tasks.

\section{Additional Experimental Results}\label{secC}

\subsection{Additional Privacy Analysis}
\label{SecC1}

To further assess whether the generated samples overly resemble individual real records, we evaluate the privacy characteristics of synthetic data using nearest-neighbor based metrics, including Distance to Closest Record (DCR) and Nearest Neighbor Distance Ratio (NNDR). A larger DCR indicates that synthetic samples are farther away from their closest real counterparts, while a larger
NNDR suggests lower similarity between synthetic and real samples.
Table~\ref{tab:privacy} reports the privacy evaluation results on the Home Credit dataset. HyFi-Flow achieves competitive privacy characteristics, with a mean NNDR of 0.9386 and a mean DCR of 5.9622. Although TabDDPM obtains higher privacy scores, it exhibits substantially weaker fidelity and downstream utility performance, suggesting that larger distances from real samples do
not necessarily indicate higher-quality synthetic data. Overall, HyFi-Flow maintains a favorable balance between synthetic data realism, predictive utility, and sample-level privacy preservation.
\begin{table}[t]
\centering
\caption{Privacy evaluation on the Home Credit dataset. Higher NNDR and higher DCR indicate better privacy protection (i.e., lower similarity between synthetic and real samples).}
\label{tab:privacy}
\begin{tabular}{lcc}
\toprule
Model & Mean NNDR $\uparrow$ & Mean DCR $\uparrow$ \\
\midrule
CTGAN                    & 0.9605  & 8.9015  \\
TVAE                     & 0.9347  & 4.7999  \\
TabDDPM                  & 0.9741  & 140.9948  \\
FourierFlow (dec.)       & 0.9674  & 18.0347  \\
TimeGAN (joint)          & 0.9581  & 5.5012  \\
TimeVAE (joint)          & 0.9648  & 12.9547  \\
\midrule
\textbf{HyFi-Flow (ours)} & 0.9386  & 5.9622 \\
\bottomrule
\end{tabular}
\vspace{0.5em}
\end{table}

\subsection{Raw Downstream Prediction Scores}\label{secC2}

To provide a detailed view of downstream predictive utility, we report the raw prediction scores obtained under the Train-on-Synthetic, Test-on-Real (TSTR) protocol before normalization into the utility retention rate. As described in Section~\ref{sec5}, the downstream tasks vary across datasets according to their label availability and characteristics. Specifically, the Fannie Mae dataset is evaluated using regression on Original Unpaid Principal Balance (UPB) with the coefficient of determination ($R^2$), while the Home Credit and proprietary datasets are evaluated using binary classification with Macro-F1 scores.

Table~\ref{tab:downstream_raw} reports the corresponding scores for all generative models and the oracle Train-on-Real, Test-on-Real (TRTR) reference. Negative $R^2$ values on the Fannie Mae dataset indicate that models trained on synthetic data fail to generalize to the real test distribution and perform worse than the mean prediction baseline. These cases result in zero utility retention after applying the non-negative normalization described in Section~\ref{subsec5.2}.
\begin{table}[t]
\centering
\caption{Raw downstream predictive performance before utility normalization.}
\label{tab:downstream_raw}

\begin{tabular}{lllc}
\toprule
Dataset & Task (Metric) & Model & Score \\
\midrule

\multirow{8}{*}{Fannie Mae}
& \multirow{8}{*}{UPB Regression ($R^2$)}
& TRTR & 0.6990 \\
& & CTGAN & 0.1214 \\
& & TVAE & 0.2125 \\
& & TabDDPM & -8.6407 \\
& & FourierFlow & -0.0343 \\
& & TimeGAN & -1.5017 \\
& & TimeVAE & -0.8198 \\
& & HyFi-Flow & 0.1622 \\

\midrule

\multirow{8}{*}{Home Credit}
& \multirow{8}{*}{Default Classification (Macro-F1)}
& TRTR & 0.6280 \\
& & CTGAN & 0.5106 \\
& & TVAE & 0.4706 \\
& & TabDDPM & 0.3870 \\
& & FourierFlow & 0.5354 \\
& & TimeGAN & 0.4782 \\
& & TimeVAE & 0.5066 \\
& & HyFi-Flow & \textbf{0.6071} \\

\midrule

\multirow{8}{*}{Private Data}
& \multirow{8}{*}{Overdue Classification (Macro-F1)}
& TRTR & 0.7974 \\
& & CTGAN & 0.3371 \\
& & TVAE & 0.4247 \\
& & TabDDPM & 0.2000 \\
& & FourierFlow & 0.3909 \\
& & TimeGAN & 0.2253 \\
& & TimeVAE & 0.4108 \\
& & HyFi-Flow & \textbf{0.6061} \\

\bottomrule
\end{tabular}
\end{table}



\clearpage
\makeatletter
\AtEndDocument{%
  \immediate\write\@auxout{\string\csxdef{lastpage}{\the\numexpr\value{page}-1\relax}}%
}
\makeatother
\end{document}